\documentclass{article}
\usepackage{iclr2027_conference,times}
\usepackage{amsmath}
\usepackage{graphicx}
\usepackage{hyperref}
\usepackage{url}

\title{Orthogonal Looped Transformer}
\author{%
Zijie Yu$^{1}$, Teng Long$^{2}$, Yue Song$^{1,\dagger}$ \\[3pt]
\normalfont $^{1}$College of AI, Tsinghua University \\
\normalfont $^{2}$University of Trento}

\iclrfinalcopy

\begin{document}
\maketitle
\lhead{}

\begingroup
\renewcommand{\thefootnote}{\fnsymbol{footnote}}
\footnotetext[2]{Denotes corresponding author.}
\endgroup

\begin{abstract}
Looped Transformers increase computational depth by reusing the
same layers, but inference cost grows with each additional loop.
We introduce the \emph{Orthogonal Looped Transformer} (OLT),
which constrains each attention and MLP update to be orthogonal
to the hidden state entering that branch. At matched training token
budgets, OLT lowers validation perplexity at both 4 and 8 loops
across four language model backbones (81M--330M parameters).
At 8 loops, it also improves mean five-shot accuracy across
11 downstream tasks on every backbone. With just 4 loops, OLT
achieves perplexity comparable to that of the 8-loop baseline
while increasing decoding throughput by 65--67\%. Together,
these results show that controlling the direction of residual
updates can make each loop more effective.
\end{abstract}

\section{Introduction}

Looped Transformers have gained popularity as a way to increase
computational depth by reusing the same layers~\citep{geiping2025huginn,zhu2025ouro}.
Each additional loop allows a language model to refine its
representations before predicting the next token, but costs
a full pass through the shared stack.
\emph{Can we make each loop more effective so that fewer loops are needed to achieve comparable performance?}

Recent work has explored how to weight residual updates across
loops~\citep{xu2026loop,yao2026arloop}. These approaches mainly focus on regulating the magnitude of residual updates or determining how much information from earlier loops to retain.
However, the effect of an update also depends on its \emph{direction}, which remains comparatively underexplored in looped Transformers.

\begin{figure}[htb]
    \centering
    \includegraphics[width=0.80\linewidth]{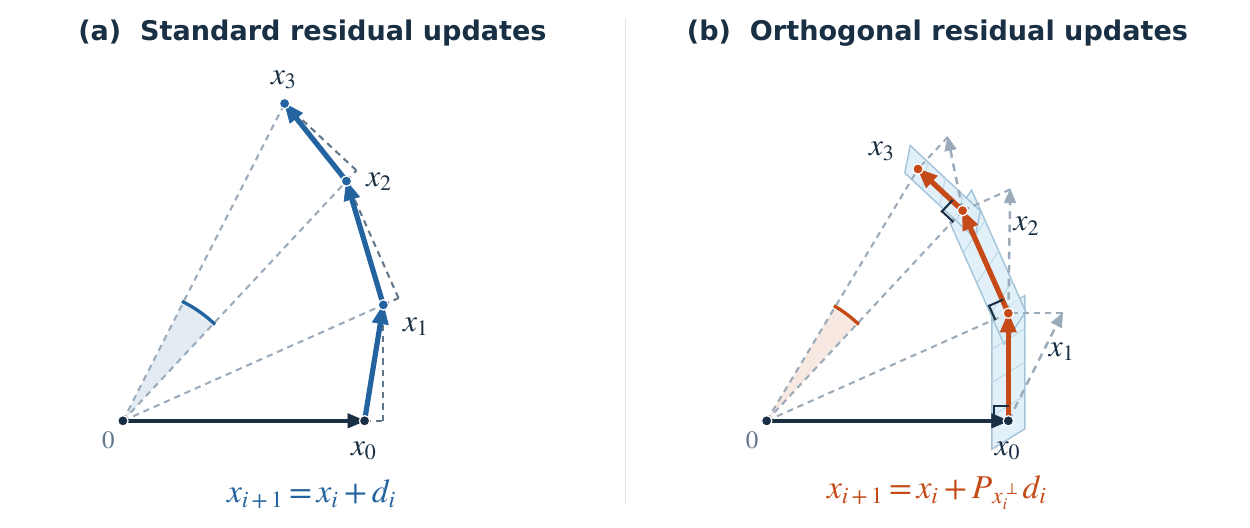}
    \caption{\textbf{Geometry of successive residual updates.}
    Standard residuals add the full branch output $d_i$ (blue).
    OLT adds only its projection onto the subspace orthogonal to the
    current state $x_i$ (orange).}
    \label{fig:olt-trajectory}
\end{figure}

Unlike conventional Transformers, where successive layers have
independent parameters, looped Transformers repeatedly apply
the same layers to representations they have already helped
to shape.
Previous work has observed that residual updates from the same
layer are positively correlated across loops~\citep{wang2026loopmup}.
Such correlations raise the possibility that a shared layer
repeatedly reinforces directions it introduced on an earlier pass. In a pre-norm Transformer,
even a large update along the current hidden state can leave
the normalized input to the next sublayer nearly unchanged.
We therefore hypothesize that constraining residual updates to
be orthogonal to the current hidden state can make repeated
applications of shared layers more effective.

Building on orthogonal residual updates~\citep{oh2025orthogonal,he2026directional},
we propose the \emph{Orthogonal Looped Transformer} (OLT).
Before adding an attention or MLP update to the residual stream,
OLT removes the component parallel to the hidden state entering
that branch. As each token's state evolves across loops, the
direction removed by the projection changes with it. Fig.~\ref{fig:olt-trajectory} illustrates how the
orthogonal subspace changes as the token's hidden state evolves.


Across four backbones (81M--330M parameters) trained with four
or eight loops, OLT achieves lower validation perplexity than
the standard looped Transformer in all eight settings. \textbf{\emph{OLT achieves comparable validation perplexity with half as many loops}}. On the three larger backbones, four-loop OLT
trails the eight-loop baseline by just 0.04--0.07 perplexity
points. At 81M parameters, four-loop OLT outperforms the
eight-loop baseline (16.06 vs.\ 16.20). On a single NVIDIA A100, OLT takes 6.7\% more time per token on average at a fixed loop count. Even with this overhead, \textbf{\emph{four-loop OLT decodes 65--67\% more tokens per second than the eight-loop baseline across all four backbones}}. Taken together, these results suggest that controlling the direction of residual updates can make each pass through the shared layers more effective in looped Transformers.

\section{Related Work}

\subsection{Residual Updates in Looped Transformers}

Looped Transformers increase computational depth by repeatedly
applying a shared stack of layers~\citep{dehghani2019universal}.
In language models such as Huginn~\citep{geiping2025huginn} and
Ouro~\citep{zhu2025ouro}, each pass through the stack can effectively
refine the token representations produced by the preceding pass.
Each layer thus revisits a representation that it has already
helped to shape.

To make each additional loop more effective, recent work has
explored how to balance new residual updates with information from earlier loops. One approach is to control the magnitude of the new updates (i.e., residual scaling).
Loop-$\mu$P~\citep{wang2026loopmup} shows that,
updates from the same layer are positively correlated across
loops and thus tend to reinforce one another.
To limit their cumulative effect, Loop-$\mu$P scales each
residual branch by a factor of $1/N$ for $N$ loops.
Loo-P~\citep{xu2026loop} further allows the scale to vary
across loops and between attention and MLP branches.
Another complementary approach is to let each sublayer learn which
earlier contributions to reuse.
ARLoop~\citep{yao2026arloop} constructs each sublayer's input
by attending over earlier residual blocks, while
Loopback~\citep{ouyang2026loopback} attends over individual
updates with a bias toward recent ones.

\subsection{Orthogonal Residual Updates}

Residual scaling controls the magnitude of an update, but its
direction also matters. In a pre-norm Transformer, an update
that merely increases the norm of the hidden state leaves the
input to the next sublayer nearly unchanged. \citet{oh2025orthogonal} proposed adding only the component
of each residual update orthogonal to the incoming state.
This modification improved image classification accuracy in
both ResNets~\citep{he2016deep} and Vision Transformers~\citep{dosovitskiy2021image}.

\citet{he2026directional} compared two ways of imposing
orthogonality in self-attention and found that both lowered
validation loss during language model pretraining.
The \emph{value-space projection} used in exclusive
self-attention~\citep{zhai2026exclusive} and
Looped-DiT~\citep{chng2026looped} removes the component of
each head's output parallel to the value vector of the token.
The \emph{residual-stream projection} removes the component
of the full attention output parallel to the incoming hidden
state. Since this second rule requires only the input and
output of a residual branch, it applies equally well to MLPs.

We ask whether orthogonal residual updates are particularly
beneficial when a language model repeatedly applies the same
layers. At every loop, our OLT projects the output of each attention and MLP branch onto the subspace orthogonal to the input of that branch.

\begin{figure}[tbp]
    \centering
    \includegraphics[width=\linewidth]{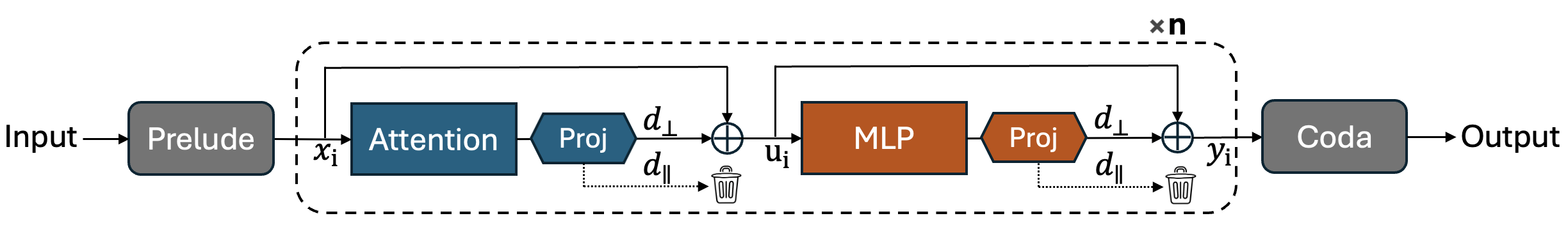}
   \caption{\textbf{Orthogonal residual updates in a shared layer.}
    Each circled plus adds the orthogonal component to the residual stream.
    At token position $i$, the attention update satisfies
    $(u_i-x_i)\perp x_i$ and the MLP update satisfies
    $(y_i-u_i)\perp u_i$.}
    \label{fig:olt-layer}
\end{figure}

\section{Orthogonal Looped Transformers}
\subsection{Looped Transformer Backbone}
\label{sec:olt-backbone}

Fig.~\ref{fig:olt-layer} displays an overview of our architecture. As can be observed, our OLT uses a decoder-only backbone
with a \emph{prelude}, a shared stack of $L$ Transformer layers, and
a \emph{coda}~\citep{schwethelm2026isodepth}. The prelude encodes the
input sequence once, producing a representation $e$ that we use
both to initialize the recurrent state $h_0=e$, and to condition
each subsequent loop.

At the start of loop $t$, we concatenate $e$ with the previous state
$h_{t-1}$ along the hidden dimension at each token position. A learned
linear map $W_{\mathrm{inj}}$ then projects the concatenated vector back
to the model width. Denoting the resulting sequence by $m_t$ and
the shared stack by $F_\theta$, we write the recurrence as
\begin{equation}
    m_t = W_{\mathrm{inj}}[e\,;\,h_{t-1}],
    \qquad h_t = F_\theta(m_t;s_t),
    \qquad t=1,\ldots,N .
    \label{eq:olt-recurrence}
\end{equation}
The first layer of $F_\theta$ receives $m_t$, and the last layer
returns $h_t$. The weights $\theta$ are shared across all $N$ loops,
while $s_t$ sets the residual step size for loop $t$. To predict
the next token after $t$ loops, we pass $h_t$ through the coda and
the language modeling head.

\subsection{Orthogonal Residual Updates}
\label{sec:olt-updates}

At loop $t$, a standard residual connection updates a token's
hidden state $z$ to $z+s_t d$, where $s_t$ is the step size, and $d$ is the output of the
attention or MLP branch. Our OLT constrains the update to be
orthogonal to $z$. For $z\ne 0$, we first compute the component
of $d$ parallel to $z$,
\begin{equation}
    d_{\parallel} = \frac{\langle d,z\rangle}{\|z\|^2}\,z .
    \label{eq:olt-decomposition}
\end{equation}
We then subtract $d_{\parallel}$
from the branch output and add only the orthogonal component
$d-d_{\parallel}$ to the residual stream. The residual map
$\mathcal{R}_t$ returns the updated hidden state
\begin{equation}
    \mathcal{R}_t(z,d) \mathrel{:=} z+s_t(d-d_{\parallel}).
    \label{eq:olt-residual}
\end{equation}
Here if $d$ is parallel to $z$, the branch leaves the hidden state
unchanged. If $d$ is already orthogonal to $z$, we recover the
standard residual update.

\paragraph{Application to a shared layer.}
We apply $\mathcal{R}_t$ independently at each token position,
first to the attention output and then to the MLP output
(see Fig.~\ref{fig:olt-layer}). Let $x$ denote the layer input,
$u$ the state after attention, and $y$ the layer output. The
two successive updates are
\begin{equation}
    \begin{aligned}
        d_A &= \mathrm{Attn}(\mathrm{RMSNorm}_A(x)),
        & u &= \mathcal{R}_t(x,d_A), \\
        d_M &= \mathrm{MLP}(\mathrm{RMSNorm}_M(u)),
        & y &= \mathcal{R}_t(u,d_M).
    \end{aligned}
    \label{eq:olt-layer}
\end{equation}
Here $\mathrm{Attn}$ includes the output projection that combines
the attention heads. We project the resulting vector $d_A$
orthogonally to $x$. Since the MLP receives the state updated by
attention, we project $d_M$ orthogonally to $u$. In both cases,
the reference vector is the residual state before RMSNorm.


\paragraph{Computational Complexity.}
For a hidden dimension of $D$, each orthogonal projection
requires approximately $6D$ additional FLOPs per token.
Applying the projection to both attention and MLP branches
therefore introduces approximately $12D$ additional FLOPs
per Transformer layer.
The matrix multiplications for the query, key, value, and
output projections in attention, together with the two MLP
projections, require approximately $24D^2$ FLOPs per token
for an MLP expansion ratio of four.
Thus, the relative FLOP overhead of orthogonal projection
is bounded by approximately $1/(2D)$, which is less than
0.08\% of the total FLOPs across all our evaluated backbones.

\begin{table}[tbp]
    \centering
    \caption{\textbf{Backbones and training budgets.}
    The 321M model has a deeper,
    narrower stack than the 330M model.}
    \label{tab:backbones}
    \begin{tabular}{lrrrrrr}
        \hline
        Backbone & Width & Prelude & Shared & Coda & Parameters & Training tokens \\
        \hline
        81M    & 640   & 2 & 4 & 2 & 81M     & 955M   \\
        168M   & 1,024 & 2 & 4 & 2 & 168M    & 3.369B \\
        330M & 1,536 & 2 & 4 & 2 & 329.74M & 6.595B \\
        321M & 1,280 & 3 & 6 & 3 & 321.32M & 6.426B \\
        \hline
    \end{tabular}
\end{table}

\section{Experiments}
\subsection{Experimental Setup}
\label{sec:experimental-setup}

\paragraph{Models and training.} For each backbone, we train separate models with four and eight loops on the same number of tokens from FineWeb-Edu. We follow \citet{schwethelm2026isodepth} in training the 81M model
on 955M tokens and use approximately 20 tokens per parameter for the
larger models~\citep{hoffmann2022chinchilla}. All runs use a context
length of 2,048 and a global batch of 262,144 tokens per optimizer step. Table~\ref{tab:backbones} summarizes the detailed training setting. 

\paragraph{Residual updates.} In the shared stack, the standard looped Transformer scales each
attention and MLP update by $1/N$, where $N$ is the number of
loops~\citep{wang2026loopmup}. OLT uses the same base scale,
projects both updates, and learns one step size per loop. Both
models use learned linear input injection. We apply RMSNorm
before each branch and after the coda, with no additional
normalization at loop boundaries.

\paragraph{Evaluation.} We match runs by backbone, loop count, training tokens, random seed, optimizer settings, and learning-rate schedule. We evaluate each model at its training depth on the same validation tokens and
report perplexity (PPL), the exponential of the mean negative
log-likelihood (NLL) per token. At eight loops, we also report five-shot
accuracy averaged equally across 11 tasks.

\paragraph{Inference benchmarking.} We measure inference throughput on a single NVIDIA A100
(40\,GB) using BF16, FlashAttention-2, a batch size of one,
and a separate KV cache for each loop. All models are randomly
initialized and benchmarked on identical token sequences.
For prefill, we process eight prompts of 1,024 tokens each.
For decoding, we first populate the KV cache with a 1,024-token
prompt and then measure the time required to process 64 fixed
tokens sequentially.

\subsection{Language Modeling Across Scales}
\label{sec:language-modeling-across-scales}

Table~\ref{tab:language-modeling-across-scales} compares OLT with
the standard looped Transformer, Loo-P~\citep{xu2026loop}, and
ARLoop~\citep{yao2026arloop} at eight training and inference loops.
Averaged over the four backbones and 11 downstream tasks, OLT
improves five-shot accuracy from \textbf{44.81\%} to \textbf{45.88\%} over the standard looped Transformer. Moreover, OLT achieves the highest mean accuracy and the lowest reported validation perplexity on every backbone.

The gains are most pronounced at 81M model, where OLT
improves accuracy on 9 of the 11 tasks and raises mean
accuracy from \textbf{37.38\%} to \textbf{39.42\%}. The largest improvement occurs on BoolQ, where accuracy increases by \textbf{12.51\%},
from \textbf{49.72\%} to \textbf{62.23\%}.

\begin{table}[tbp]
    \centering
    \caption{\textbf{Eight-loop language modeling results.}
    Task scores are five-shot accuracies (\%). Bold marks the best
    reported value in each column for a given backbone.}
    \label{tab:language-modeling-across-scales}
    \scriptsize
    \setlength{\tabcolsep}{2pt}
    \renewcommand{\arraystretch}{1.22}
    \resizebox{\linewidth}{!}{%
    \begin{tabular}{@{}l*{13}{r}@{}}
        \hline
        \noalign{\vskip 3pt}
        Method & PPL $\downarrow$ & ARC-C & ARC-E & CSQA & BoolQ & Hella. & PIQA & OBQA & QASC & SciQ & SIQA & QuaRTz & Mean $\uparrow$ \\[2pt]
        \hline\noalign{\vskip 2pt}
        \multicolumn{14}{@{}l}{\textbf{81M, 36 layers}, $[2\mathrm{L} \to 4\mathrm{L}(\times 8) \to 2\mathrm{L}]$, \textbf{955M tokens}} \\
        \noalign{\vskip 2pt}\hline\noalign{\vskip 2pt}
        Standard & 16.2040 & 23.12 & 41.62 & 26.21 & 49.72 & 30.24 & 60.45 & 27.00 & \textbf{19.55} & 45.50 & 37.05 & 50.77 & 37.38 \\
        Loo-P & 16.6084 & 22.78 & 40.74 & 26.78 & 43.88 & 29.83 & 59.74 & \textbf{28.80} & 17.82 & 46.40 & 35.98 & 51.28 & 36.73 \\
        ARLoop & 17.9766 & 22.44 & 38.13 & 24.57 & 38.69 & 28.38 & 58.87 & 26.80 & 14.36 & 42.00 & 36.85 & 50.77 & 34.71 \\
        OLT & \textbf{16.0225} & \textbf{24.32} & \textbf{43.56} & \textbf{28.42} & \textbf{62.23} & \textbf{30.71} & \textbf{60.61} & 26.80 & 19.22 & \textbf{47.90} & \textbf{38.33} & \textbf{51.53} & \textbf{39.42} \\
        \hline\noalign{\vskip 2pt}
        \multicolumn{14}{@{}l}{\textbf{168M, 36 layers}, $[2\mathrm{L} \to 4\mathrm{L}(\times 8) \to 2\mathrm{L}]$, \textbf{3.369B tokens}} \\
        \noalign{\vskip 2pt}\hline\noalign{\vskip 2pt}
        Standard & 11.9783 & 26.19 & 49.45 & 34.56 & 61.90 & 37.20 & 64.20 & \textbf{31.60} & 26.78 & 58.30 & 40.63 & 51.53 & 43.85 \\
        Loo-P & 12.1122 & \textbf{26.79} & 50.55 & \textbf{37.51} & 62.05 & 37.42 & 64.20 & 31.40 & \textbf{28.73} & 60.00 & 39.61 & 52.42 & 44.61 \\
        ARLoop & 13.4738 & 24.23 & 41.62 & 26.70 & 55.14 & 31.08 & 61.21 & 28.20 & 17.93 & 46.60 & 36.85 & 51.79 & 38.30 \\
        OLT & \textbf{11.8739} & 26.54 & \textbf{50.88} & 34.48 & \textbf{62.23} & \textbf{38.52} & \textbf{65.18} & 31.20 & 26.67 & \textbf{60.50} & \textbf{42.22} & \textbf{53.70} & \textbf{44.74} \\
        \hline\noalign{\vskip 2pt}
        \multicolumn{14}{@{}l}{\textbf{330M, 36 layers}, $[2\mathrm{L} \to 4\mathrm{L}(\times 8) \to 2\mathrm{L}]$, \textbf{6.595B tokens}} \\
        \noalign{\vskip 2pt}\hline\noalign{\vskip 2pt}
        Standard & 10.0528 & \textbf{31.06} & 58.29 & 40.38 & 61.93 & \textbf{45.37} & \textbf{66.54} & 34.20 & \textbf{36.93} & 68.10 & \textbf{43.45} & 51.02 & 48.84 \\
        Loo-P & 10.0939 & 30.55 & 58.88 & \textbf{43.98} & 60.37 & 45.08 & 66.16 & 36.60 & 36.72 & \textbf{70.10} & 43.14 & 52.42 & 49.45 \\
        ARLoop & 12.6881 & 27.13 & 47.43 & 30.14 & 49.17 & 34.16 & 63.66 & 29.40 & 21.38 & 50.90 & 38.59 & 52.68 & 40.42 \\
        OLT & \textbf{10.0009} & 30.89 & \textbf{60.14} & 42.01 & \textbf{62.35} & 45.21 & 66.27 & \textbf{37.20} & 35.42 & 69.90 & 42.58 & \textbf{52.93} & \textbf{49.54} \\
        \hline\noalign{\vskip 2pt}
        \multicolumn{14}{@{}l}{\textbf{321M, 54 layers}, $[3\mathrm{L} \to 6\mathrm{L}(\times 8) \to 3\mathrm{L}]$, \textbf{6.426B tokens}} \\
        \noalign{\vskip 2pt}\hline\noalign{\vskip 2pt}
        Standard & 10.0495 & \textbf{31.06} & 57.53 & 40.38 & 62.14 & 45.83 & \textbf{67.30} & \textbf{36.20} & 36.18 & 68.90 & 43.30 & 52.17 & 49.18 \\
        Loo-P & 10.0741 & 30.55 & \textbf{58.42} & 39.64 & 61.62 & 45.55 & 66.87 & 34.60 & 35.64 & 68.70 & 43.04 & \textbf{53.95} & 48.96 \\
        ARLoop & 12.2423 & 26.28 & 48.11 & 30.14 & 62.17 & 35.60 & 63.33 & 31.80 & 20.52 & 54.00 & 37.72 & 51.66 & 41.94 \\
        OLT & \textbf{9.9909} & 30.80 & 58.33 & \textbf{42.92} & \textbf{62.20} & \textbf{46.27} & 66.97 & 35.60 & \textbf{38.44} & \textbf{69.70} & \textbf{43.76} & 52.93 & \textbf{49.81} \\
        \hline
    \end{tabular}%
    }
\end{table}

\subsection{Can Four Loops Match Eight?}
\label{sec:olt-fewer-loops}

The consistent improvements of OLT at a fixed loop count
raise a practical question. Can we reduce the computational
cost of looped Transformers while maintaining their language
modeling performance? To this end, we compare four-loop OLT
with the standard eight-loop Transformer across all four
backbones, keeping their training token budgets fixed.

\begin{figure}[htbp]
    \centering
    \includegraphics[width=\linewidth]{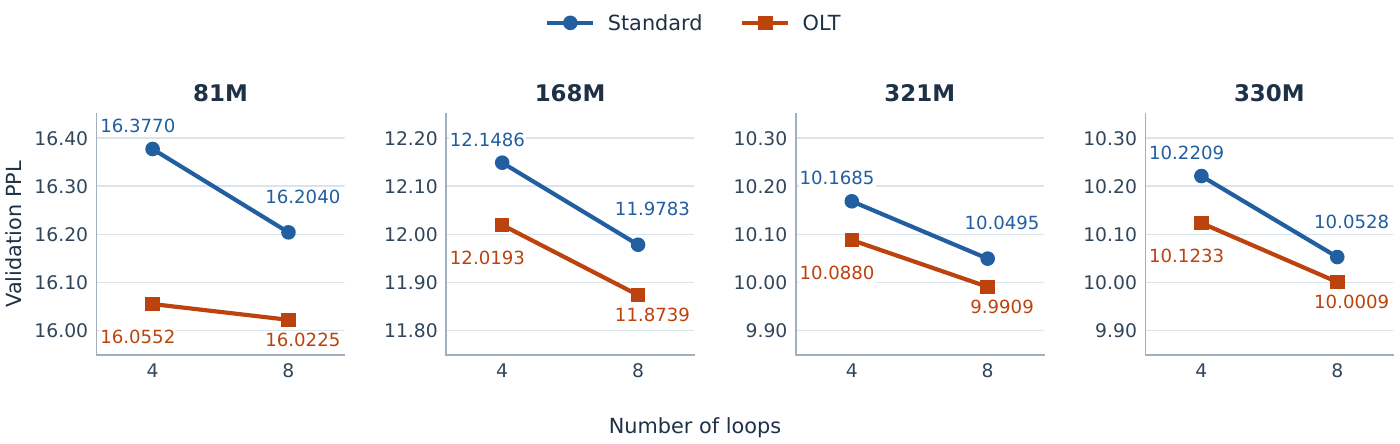}
    \caption{\textbf{Validation perplexity at four and eight loops.}
    Lower values are better. Each backbone uses the same training
    token budget at both loop counts. All panels span 0.50 PPL units with tick marks every 0.10 units.}
    \label{fig:olt-scaling}
\end{figure}

Figure~\ref{fig:olt-scaling} shows that \emph{by switching to
OLT, we can halve the number of loops from eight to four
with a maximum increase of just 0.07 perplexity points
across all four backbones.} The largest increase occurs at
330M parameters, where perplexity rises from 10.053 to
10.123. At 168M and 321M parameters, the difference narrows
to approximately 0.04 points. Remarkably, at 81M parameters, four-loop OLT even surpasses the eight-loop baseline, reducing perplexity from 16.204
to 16.055. 

\paragraph{Inference efficiency.} Although four-loop OLT achieves comparable perplexity to the
eight-loop baseline, the additional cost of orthogonal projections
reduces the speedup we can expect from halving the loop count.
To quantify this overhead, we benchmark both models at four and
eight loops, with the projection, step scaling, and residual
addition fused into a single Triton kernel for each branch in OLT.

As shown in Table~\ref{tab:olt-throughput}, at a fixed loop count,
OLT increases the time per token by 3.1--8.3\% during prefill
and 5.8--7.8\% during decoding. This overhead is substantially
outweighed by the computational savings from running fewer loops.
Across all four backbones, \emph{four-loop OLT achieves
$1.61$--$1.72\times$ higher prefill throughput and
$1.65$--$1.67\times$ higher decoding throughput than the
eight-loop baseline.} At 81M parameters, OLT improves both
inference efficiency and language modeling performance, increasing
decoding throughput from 40.91 to 68.45 tokens per second while
reducing validation perplexity from 16.204 to 16.055.

\begin{table}[htbp]
    \centering
    \caption{\textbf{Inference throughput (tokens/s).}
    Speedup is the ratio of four-loop OLT throughput to
    eight-loop baseline throughput. We report the median
    of three trials after warm-up.}
    \label{tab:olt-throughput}
    \small
    \setlength{\tabcolsep}{5pt}
    \begin{tabular}{@{}llrrrrr@{}}
        \hline
        & & \multicolumn{2}{c}{4 loops} & \multicolumn{2}{c}{8 loops} & \\
        \cline{3-4}\cline{5-6}
        Backbone & Phase & Standard & OLT & Standard & OLT & Speedup \\
        \hline
        81M & Prefill & 68,223 & 64,370 & 39,152 & 36,721 & $\mathbf{1.64}\times$ \\
         & Decode & 73.06 & 68.45 & 40.91 & 38.29 & $\mathbf{1.67}\times$ \\
        \hline
        168M & Prefill & 68,755 & 64,078 & 39,730 & 36,681 & $\mathbf{1.61}\times$ \\
         & Decode & 72.64 & 67.95 & 41.08 & 38.11 & $\mathbf{1.65}\times$ \\
        \hline
        330M & Prefill & 69,277 & 65,319 & 40,363 & 37,857 & $\mathbf{1.62}\times$ \\
         & Decode & 73.76 & 69.41 & 41.55 & 39.29 & $\mathbf{1.67}\times$ \\
        \hline
        321M & Prefill & 47,768 & 44,146 & 25,715 & 24,935 & $\mathbf{1.72}\times$ \\
         & Decode & 48.76 & 45.47 & 27.23 & 25.41 & $\mathbf{1.67}\times$ \\
        \hline
    \end{tabular}
\end{table}

\subsection{Ablation Studies}

We first examine how much the attention and MLP projections
each contribute to the performance of OLT. Then we turn to investigating
whether orthogonal residual updates can offer similar benefits
in Transformers without weight sharing.

\begin{table}[htbp]
    \centering
    \caption{\textbf{Effect of projecting different residual
    branches.} We report validation perplexity averaged over
    two random seeds. Bold indicates the lowest perplexity
    in each configuration.}
    \label{tab:branch-projection}
    \begin{tabular}{lrrrrr}
        \hline
        Backbone & Loops & Standard & Attention only & MLP only & OLT (both) \\
        \hline
        81M & 4 & 16.3770 & 16.1337 & 16.1522 & \textbf{16.0552} \\
        81M & 8 & 16.2040 & 16.2725 & 16.2579 & \textbf{16.0225} \\
        168M & 4 & 12.1486 & 12.0331 & 12.0392 & \textbf{12.0193} \\
        168M & 8 & 11.9783 & 11.9012 & 11.8964 & \textbf{11.8739} \\
        \hline
    \end{tabular}
\end{table}

\paragraph{Which branches should we project?} We independently enable or disable the projection in the attention and MLP branches of the shared stack. As shown in Table~\ref{tab:branch-projection}, projecting both yields the lowest perplexity in every configuration. The two variants perform similarly, differing by less than 0.02 perplexity points in every configuration.

\begin{table}[htbp]
    \centering
     \caption{\textbf{Orthogonal residual updates without weight
    sharing.} Validation perplexity of a 20-layer non-looped
    Transformer, averaged over seeds.}
    \label{tab:untied-projection}
    \begin{tabular}{lrr}
        \hline
        Training setting & Standard & OLT \\
        \hline
        non-looped Transformer (955M tokens)   & \textbf{15.3100} & 15.3241 \\
        non-looped Transformer (1.624B tokens) & \textbf{14.1293} & 14.1392 \\
        \hline
    \end{tabular}
\end{table}

\paragraph{Do orthogonal updates also benefit non-looped Transformers?}
To examine whether the benefits of orthogonal updates extend
to non-looped Transformers, we construct a non-looped
counterpart of the four-loop 81M model. We replace four
passes through the shared stack with a single pass through
16 independently parameterized layers. Including the prelude
and coda, both models have the same width (640) and effective
depth (20 layers). We keep the remaining training settings
unchanged and evaluate the non-looped model at two training
token budgets.

As shown in Table~\ref{tab:untied-projection}, orthogonal
updates yield little benefit in the non-looped Transformer.
At a training budget of 955M tokens, orthogonal updates
reduce perplexity by 0.322 points in the looped model but
slightly increase it by 0.014 points in its non-looped
counterpart. A similar increase of 0.010 points persists
when we extend pretraining to 1.624B tokens.
These results suggest that orthogonal residual updates are
particularly beneficial when the same layers are applied
repeatedly.

\subsection{Geometry of Residual Updates}

The preceding ablation shows that orthogonal residual updates
improve language modeling performance in the looped Transformer
but yield little benefit in its non-looped counterpart.
To understand this difference, we first examine how the
directions of residual updates evolve across successive
applications of the same layers. We then investigate how
orthogonal projection affects the geometry of hidden state evolution 
within each loop.

\begin{table}[htbp]
    \centering
    \caption{\textbf{Alignment of residual updates across
    consecutive loops.} For the non-looped Transformer,
    we compare corresponding branches in adjacent groups
    of four layers. We average cosine similarities over
    the same 4,194,304 validation tokens,
    weighting attention and MLP equally.}
    \label{tab:cross-loop-alignment}
    \begin{tabular}{lrrrr}
        \hline
        Model & Parameters & Attention & MLP & Mean \\
        \hline
        Non-looped Transformer & 140.19M & $-0.0173$ & 0.0261 & 0.0044 \\
        Looped Transformer & 81.19M & 0.8675 & 0.8553 & 0.8614 \\
        \hline
    \end{tabular}
\end{table}

\paragraph{Alignment of residual updates across loops.}
A key motivation for OLT is that a layer may repeatedly
reinforce directions it introduced on earlier passes.
To examine whether this behavior emerges in trained models,
we revisit the looped and non-looped Transformers from the
preceding ablation, both with a width of 640 and an effective
depth of 20 layers. For each token, let $d_t$ denote the output of a particular attention or MLP branch at loop $t$. We measure the cosine
similarity $\cos(d_t,d_{t-1})$ between its outputs in
consecutive loops. For the non-looped Transformer, we divide
the 16 intermediate layers into four consecutive groups and
compare branches at corresponding positions in adjacent
groups. The prelude and coda are excluded from both models. 

Table~\ref{tab:cross-loop-alignment} reveals a striking
difference between the two architectures. The mean cosine
similarity reaches 0.8614 in the looped Transformer, compared
with just 0.0044 in its non-looped counterpart.
This alignment is equally pronounced in attention and MLP
branches, with cosine similarities of 0.8675 and 0.8553,
respectively. These results confirm that shared layers
consistently produce updates in similar directions across
successive loops, supporting our motivation for reconsidering
how these updates accumulate in the residual stream.

\begin{table}[htbp]
    \centering
    \caption{\textbf{Hidden-state rotation within each loop.}
    We report the mean angle in degrees between the input
    and output of the shared stack. Each entry reports the
    angles for the standard looped Transformer / the angles for  OLT, respectively.
    Here $N$ denotes the number of loops and $s$ the base
    residual scaling coefficient. Bold marks the final loop
    of each model.}
    \label{tab:loop-turn}
    \small
    \begin{tabular}{lcccc}
        \hline
        Loop & $N=4,\ s=1$ & $N=4,\ s=1/4$ & $N=8,\ s=1$ & $N=8,\ s=1/8$ \\
        \hline
        1 & $66.75\,/\,63.93$ & $65.22\,/\,63.78$ & $65.91\,/\,64.63$ & $69.17\,/\,65.79$ \\
        2 & $68.01\,/\,66.11$ & $63.62\,/\,61.14$ & $63.77\,/\,63.11$ & $61.65\,/\,61.06$ \\
        3 & $69.07\,/\,63.80$ & $66.20\,/\,61.11$ & $66.08\,/\,65.31$ & $62.74\,/\,61.49$ \\
        4 & $\mathbf{55.95}\,/\,\mathbf{44.30}$ & $\mathbf{54.17}\,/\,\mathbf{46.49}$ & $67.79\,/\,67.54$ & $63.73\,/\,62.08$ \\
        5 & -- & -- & $68.87\,/\,69.48$ & $64.92\,/\,62.96$ \\
        6 & -- & -- & $69.74\,/\,68.19$ & $65.20\,/\,62.82$ \\
        7 & -- & -- & $69.01\,/\,66.42$ & $67.87\,/\,64.04$ \\
        8 & -- & -- & $\mathbf{54.66}\,/\,\mathbf{40.38}$ & $\mathbf{53.96}\,/\,\mathbf{48.08}$ \\
        \hline
    \end{tabular}
\end{table}

\paragraph{Hidden-state rotation within a loop.} While OLT constrains each residual update to be orthogonal
to its incoming hidden state, the reference direction changes
after every branch. It is therefore unclear how these
individual projections collectively affect the direction
of the hidden state over an entire loop. To quantify this effect, we measure the angle between the
input $m_t$ and output $h_t$ of the shared stack at loop $t$,
\begin{equation}
    \theta_t =
    \arccos\left(
    \frac{\langle m_t,h_t\rangle}
    {\|m_t\|\,\|h_t\|}
    \right).
    \label{eq:loop-rotation}
\end{equation}
We evaluate the 168M models trained with four and eight
loops under two residual scaling schemes, $s=1$ and $s=1/N$.
For each checkpoint, we compute $\theta_t$ at the same
131,072 validation-token positions and average over positions
and two random seeds.

Interestingly, Table~\ref{tab:loop-turn} shows that
\emph{orthogonal residual updates generally lead to smaller
rotations of the hidden state over an entire loop}.
OLT produces a smaller mean angle in 23 of the 24 comparisons
across loop indices and scaling schemes. The difference is particularly pronounced in the final loop.
Across all four configurations, both models exhibit their
smallest rotation at the final loop, where the difference
between them is also the largest. For example, in the
eight-loop model with $s=1$, the angular difference remains
below $2.6^\circ$ throughout the first seven loops but
increases to $14.28^\circ$ in the final loop, where OLT
reduces the rotation from $54.66^\circ$ to $40.38^\circ$.
This suggests that OLT preserves more of the incoming
representation's direction as the model approaches its
final prediction.

\section{Conclusion}

We introduced the \emph{Orthogonal Looped Transformer} to
make each pass through the shared layers more effective.
OLT removes the component of each attention and MLP update
parallel to the token's current hidden state. As the state
evolves across loops, the projection changes even though the
layer weights remain the same. Our ablations suggest that
orthogonal updates are particularly beneficial when the same
layers are applied repeatedly.

Across all four backbones, \emph{OLT achieved comparable
language modeling performance with half as many loops}.
Practically, compared with the eight-loop baseline, four-loop OLT increased
decoding throughput by 65--67\%, with a maximum increase of
just 0.07 points in validation perplexity.

\bibliographystyle{iclr2027_conference}
\bibliography{iclr2027_conference}

@inproceedings{oh2025orthogonal,
  author = {Oh, Giyeong and Cho, Woohyun and Kim, Siyeol and Choi, Suhwan and Yu, Youngjae},
  title = {Revisiting Residual Connections: Orthogonal Updates for Stable and Efficient Deep Networks},
  booktitle = {Advances in Neural Information Processing Systems},
  volume = {38},
  year = {2025},
  url = {https://proceedings.neurips.cc/paper_files/paper/2025/hash/67c15da4a9340140c60783d9a175fd3f-Abstract-Conference.html}
}

@article{zhai2026exclusive,
  author = {Zhai, Shuangfei},
  title = {Exclusive Self Attention},
  journal = {arXiv preprint arXiv:2603.09078},
  year = {2026},
  url = {https://arxiv.org/abs/2603.09078}
}

@inproceedings{he2026directional,
  author = {He, Shwai and Zhang, Haichao and Yan, Shen},
  title = {Disentangling Representation Evolution in Transformers through Directional Decomposition},
  booktitle = {Findings of the Association for Computational Linguistics: EMNLP 2026},
  year = {2026},
  url = {https://aclanthology.org/2026.findings-emnlp.1397/}
}

@article{chng2026looped,
  author = {Chng, Yong Xien and Chen, Tianyi and Tong, Wenwen and Diao, Haiwen and Cai, Zhongang and Yang, Lei and Liu, Ziwei and Lu, Lewei and Lin, Dahua and Huang, Gao},
  title = {Looped Diffusion Transformer},
  journal = {arXiv preprint arXiv:2609.40305},
  year = {2026},
  url = {https://arxiv.org/abs/2609.40305}
}

@inproceedings{dehghani2019universal,
  author = {Mostafa Dehghani and Stephan Gouws and Oriol Vinyals and Jakob Uszkoreit and Lukasz Kaiser},
  title = {{Universal Transformers}},
  booktitle = {International Conference on Learning Representations},
  year = {2019},
  url = {https://arxiv.org/abs/1807.03819}
}

@article{geiping2025huginn,
  author = {Jonas Geiping and Sean McLeish and Neel Jain and John Kirchenbauer and Siddharth Singh and Brian R. Bartoldson and Bhavya Kailkhura and Abhinav Bhatele and Tom Goldstein},
  title = {{Scaling up Test-Time Compute with Latent Reasoning: A Recurrent Depth Approach}},
  journal = {arXiv preprint arXiv:2502.05171},
  year = {2025},
  url = {https://arxiv.org/abs/2502.05171}
}

@article{zhu2025ouro,
  author = {Rui-Jie Zhu and Zixuan Wang and Kai Hua and Tianyu Zhang and Ziniu Li and Haoran Que and Boyi Wei and Zixin Wen and Fan Yin and He Xing and Lu Li and Jiajun Shi and Kaijing Ma and Shanda Li and Taylor Kergan and Andrew Smith and Xingwei Qu and Mude Hui and Bohong Wu and Qiyang Min and Hongzhi Huang and Xun Zhou and Wei Ye and Jiaheng Liu and Jian Yang and Yunfeng Shi and Chenghua Lin and Enduo Zhao and Tianle Cai and Ge Zhang and Wenhao Huang and Yoshua Bengio and Jason Eshraghian},
  title = {{Scaling Latent Reasoning via Looped Language Models}},
  journal = {arXiv preprint arXiv:2510.25741},
  year = {2025},
  url = {https://arxiv.org/abs/2510.25741}
}

@article{schwethelm2026isodepth,
  author = {Kristian Schwethelm and Daniel R{\"u}ckert and Georgios Kaissis},
  title = {{How Much Is One Recurrence Worth? Iso-Depth Scaling Laws for Looped Language Models}},
  journal = {arXiv preprint arXiv:2604.21106},
  year = {2026},
  url = {https://arxiv.org/abs/2604.21106}
}

@article{wang2026loopmup,
  author = {Shaowen Wang and Bingrui Li and Tansheng Zhu and Ge Zhang and Wenhao Huang and Shen Yan and Jian Li},
  title = {{Loop-$\mu$P: Residual Scaling and Hyperparameter Transfer in Looped Transformers}},
  journal = {arXiv preprint arXiv:2606.18524},
  year = {2026},
  url = {https://arxiv.org/abs/2606.18524}
}

@article{xu2026loop,
  author = {Yiran Xu and Yawen Luo and Hanwen Jiang and Chongjian Ge and Zefan Cai},
  title = {{Loo-P beyond Language: Scaling Looped Transformers with Structured Residuals}},
  journal = {arXiv preprint arXiv:2611.36567},
  year = {2026},
  url = {https://arxiv.org/abs/2611.36567}
}

@article{yao2026arloop,
  author = {Yuekun Yao and Yupei Du and Dawei Zhu and Huan Sun},
  title = {{ARLoop: Fully-Open Pre-trained Looped Transformers with Attention Residuals}},
  journal = {arXiv preprint arXiv:2611.05234},
  year = {2026},
  url = {https://arxiv.org/abs/2611.05234}
}

@article{ouyang2026loopback,
  author = {Xuan Ouyang and Zefan Cai and Chenlong Zhang and Cheng Luo and Ke Wan and Junjie Hu},
  title = {{Loopback Transformer: Towards a Unified View of Residual Looped Transformers}},
  journal = {arXiv preprint arXiv:2611.07226},
  year = {2026},
  url = {https://arxiv.org/abs/2611.07226}
}

@inproceedings{hoffmann2022chinchilla,
  title = {Training Compute-Optimal Large Language Models},
  author = {Hoffmann, Jordan and Borgeaud, Sebastian and Mensch, Arthur and Buchatskaya, Elena and Cai, Trevor and Rutherford, Eliza and {de Las Casas}, Diego and Hendricks, Lisa Anne and Welbl, Johannes and Clark, Aidan and Hennigan, Tom and Noland, Eric and Millican, Katie and {van den Driessche}, George and Damoc, Bogdan and Guy, Aurelia and Osindero, Simon and Simonyan, Karen and Elsen, Erich and Rae, Jack W. and Vinyals, Oriol and Sifre, Laurent},
  booktitle = {Advances in Neural Information Processing Systems},
  year = {2022}
}

@inproceedings{he2016deep,
  title     = {Deep Residual Learning for Image Recognition},
  author    = {He, Kaiming and Zhang, Xiangyu and Ren, Shaoqing
               and Sun, Jian},
  booktitle = {Proceedings of the IEEE Conference on Computer
               Vision and Pattern Recognition},
  pages     = {770--778},
  year      = {2016}
}

@inproceedings{dosovitskiy2021image,
  title     = {An Image is Worth 16x16 Words: Transformers for
               Image Recognition at Scale},
  author    = {Dosovitskiy, Alexey and Beyer, Lucas and
               Kolesnikov, Alexander and Weissenborn, Dirk and
               Zhai, Xiaohua and Unterthiner, Thomas and
               Dehghani, Mostafa and Minderer, Matthias and
               Heigold, Georg and Gelly, Sylvain and
               Uszkoreit, Jakob and Houlsby, Neil},
  booktitle = {International Conference on Learning Representations},
  year      = {2021}
}
\end{document}